\documentclass[runningheads]{llncs}
\usepackage[T1]{fontenc}
\usepackage{newtxtext}
\usepackage[varvw]{newtxmath} 
\usepackage{graphicx}
\usepackage{booktabs}
\usepackage[hidelinks]{hyperref}
\usepackage{orcidlink} 
\usepackage{marvosym}  
\renewcommand{\orcidID}[1]{\unskip\,\orcidlink{#1}}
\usepackage{xcolor}
\definecolor{dimPlan}{HTML}{0072B2}
\definecolor{dimLoop}{HTML}{B34A00}
\definecolor{dimGround}{HTML}{007A5A}
\definecolor{dimMem}{HTML}{9A6A00}
\definecolor{dimAgent}{HTML}{A0507F}

\begin{document}

\title{Agentic AI for Long-Horizon Robotic Tasks:\\ A Qualitative Comparison of Design Approaches}
\titlerunning{Agentic AI for Long-Horizon Robotic Tasks}

\author{Michal~Johnson\,(\Letter)\orcidID{0009-0005-5298-9759} \and
Charith~Munasinghe\orcidID{0000-0001-5477-1343}\and
Lei~Fu\orcidID{0000-0001-5967-6193} \and
Jorge~Peña~Queralta\orcidID{0000-0003-3091-3217} \and
Thomas~Michael~Bohnert\orcidID{0009-0005-9591-7157} \and
Giovanni~Toffetti\orcidID{0000-0002-0740-1355}}
\authorrunning{M. Johnson et al.}

\institute{School of Engineering, Zurich University of Applied Sciences, Switzerland\\
\email{\{johm, mung, fule, penq, bohe, toff\}@zhaw.ch}}
\maketitle

\begin{abstract}
Large language models (LLMs) have given rise to digital agents that plan, call tools and reflect on their own outputs. A growing number of robot frameworks transfer this pattern to long-horizon physical tasks, using a foundation model that repeatedly decides which skill, tool or subgoal to execute next while lower-level policies or traditional controllers produce the motion. This paper analyses twenty-one such agentic robot frameworks and classifies them along five design dimensions: planning structure, feedback loop, grounding, memory persistence and agent topology. Because the frameworks differ in benchmarks, robots and metrics, we report what each paper's own experiments and ablations show and look for patterns across them. Our main observation is that eight papers compare their framework against a vision-language-action (VLA) model on the same tasks, and most of them report higher success, although the evidence does not show which design choices matter. Two further patterns limit what such results can tell us: eleven frameworks rely on a foundation model to judge whether a step succeeded, but only one reports how accurate this judgement is, and no two frameworks share a benchmark. We conclude that the field lacks a common protocol for evaluating agentic robot systems, because existing benchmarks rank models or policies rather than architectures. We outline one in which compared designs share the executor, the skill library and the foundation model, vary one design dimension at a time, and report the accuracy of their success check and the cost of the loop alongside task success.

\end{abstract}

\section{Introduction}
\label{sec:intro}

Many robot tasks involve executing dozens to hundreds of actions in sequence~\cite{wu2024mldt,xu2026baton}. We call such tasks \textit{long-horizon}. Because errors compound over the sequence~\cite{chen2026horizongap}, a single early failure can silently invalidate every later step, so a robot has to track its progress, notice failures and adapt its plan.

\begin{figure}[t]
\centering
\includegraphics[width=\linewidth]{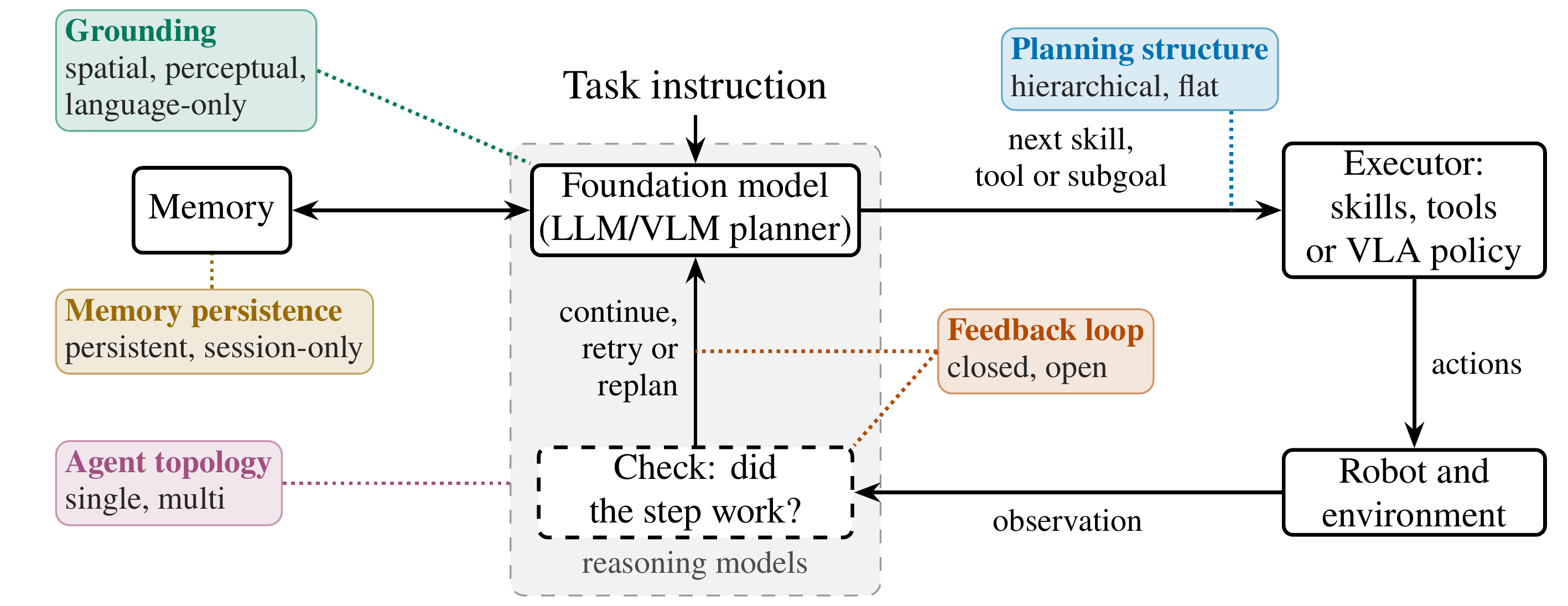}

\Description{Block diagram of the agentic loop. A task instruction goes to a foundation model (LLM or VLM planner), which exchanges information with a memory block and sends the next skill, tool or subgoal to an executor (skills, tools or a VLA policy). The executor sends actions to the robot and environment, whose observation goes to a check that asks whether the step worked. The check returns continue, retry or replan to the foundation model. The planner and the check are grouped as reasoning models. Coloured tags mark where the five design dimensions apply: planning structure, feedback loop, grounding, memory persistence and agent topology.}
\caption{The agentic loop and where the five design dimensions apply.}
\label{fig:loop}

\end{figure}

Foundation models such as large language models (LLMs) and vision-language models (VLMs) have enabled \textit{agentic} systems for this setting~\cite{chen2026horizongap,salimpour2025towards}. Adapting the definitions of Bandi et al.~\cite{bandi2025rise} and Dao et al.~\cite{dao2026agentic}, we call a system agentic if it meets two conditions. First, a foundation model is called repeatedly in the decision loop during the task. Second, its output is a decision about which lower-level capability, the \textit{executor}, to call next, such as a skill (a learned or programmed routine like grasping), a tool call or a subgoal, rather than a continuous control signal. We call a published implementation of such a system an \textit{agentic framework}. The second condition separates agentic systems from vision-language-action (VLA) models. A VLA maps perception and language directly to motor commands inside one network. Fig.~\ref{fig:loop} shows the resulting loop and where the design dimensions of Sect.~\ref{sec:taxonomy} apply.

Recent surveys cover parts of this area. Salimpour et al.~\cite{salimpour2025towards} classify LLM- and VLM-driven robot autonomy, but not with a focus on long horizons. Chen et al.~\cite{chen2026horizongap} review long-horizon LLM agents, mostly outside robotics. This paper covers the intersection, agentic frameworks for long-horizon \textit{robotic} tasks, with three contributions:
\begin{itemize}
\item \textbf{Comparison.} An overview of twenty-one frameworks, reporting the design, evaluation and limits of each from its own results and ablations (Sect.~\ref{sec:strategies}, Table~\ref{tab:taxonomy}).
\item \textbf{Classification.} Five design dimensions that place each framework on all of them at once, rather than in one category (Sect.~\ref{sec:taxonomy}).
\item \textbf{Definition.} Two checkable conditions that separate agentic robot systems from end-to-end VLA models (Sect.~\ref{sec:intro}) and decide boundary cases (Sect.~\ref{sec:method}).
\end{itemize}

\section{Methodology}
\label{sec:method}

We present a qualitative comparison of a representative sample rather than a systematic review. We included a framework if it met four criteria. First, an LLM or VLM acts as a reasoning component in a robotic task pipeline, not only as a perception module. Second, the task needs several interdependent actions. Third, the paper reports enough architectural detail to assess its design independently of the authors' framing. Fourth, it was published or preprinted in 2024 or later. We excluded work without a physical or simulated robot, papers that argue for an approach without implementing it, and versions superseded by the same authors.

From the frameworks that met these criteria we selected twenty-one. Together they cover every design dimension in Sect.~\ref{sec:taxonomy} with more than one example. All report a quantitative evaluation except RAI and ROSA. We include these two as open-source ROS frameworks with demonstrations only. The first LLM planners for robots, such as Code as Policies~\cite{liang2022codeaspolicies}, from 2022 and 2023, fall before the 2024 cutoff. ReKep~\cite{huang2024rekep} calls a VLM once per task and leaves execution and recovery to an optimizer, so it fails the first condition of our definition. GRHP~\cite{li2026grhp} also calls a VLM once to write the subtask plan, and a trained decoder chooses every action, so it fails both conditions. Hi Robot~\cite{shi2025hirobot} calls a VLM every second to choose the next command for a VLA policy and is included. In each of the remaining frameworks, a foundation model is called repeatedly during the task and names the next skill, tool or subgoal, and VoLo and 2AM show that this holds even when a VLA does the acting. VoLo's~\cite{chen2026volo} VLM orchestrator delegates subtasks to $\pi_{0.5}$, which it can interrupt, also calls perception models and grasp primitives, and checks progress about every five seconds. In 2AM~\cite{hu20262am}, a multimodal agent holds all task memory and, after each short action chunk, sends a stateless VLA the current subtask together with optional image points for grasping, placing and moving.

\section{Classification Framework}
\label{sec:taxonomy}

We classify each framework along five independent dimensions (Fig.~\ref{fig:loop}), so no framework is forced into a single category. Three of them follow the ingredients that Bandi et al.~\cite{bandi2025rise} name for agentic AI: planning, memory and reflection. We add grounding and agent topology, which describe how a robot framework ties its reasoning to the physical scene, and how it splits reasoning across models.
\begin{itemize}
\item \textit{\textcolor{dimPlan}{Planning structure}} asks how the task is broken down. Splitting a long task into levels keeps each model call small. Task-and-motion planning also uses levels, but it needs a hand-specified symbolic model of the actions, and its search grows quickly with the number of objects and steps~\cite{garrett2021integrated}, whereas an LLM planner needs only skills described in text. A framework is hierarchical when a higher level delegates subgoals to a lower level that decides itself how to reach them, such as a second planner, a sub-agent or a language-conditioned VLA. It is flat when the model directly calls fixed skills or tools, or writes code that calls them, so each step runs without further decisions.
\item \textit{\textcolor{dimLoop}{Feedback loop}} asks whether the framework notices a failed step before errors compound. A policy learned end to end has no explicit success check. In a closed loop, a model or the environment checks whether each step worked, and the framework corrects course. An open loop has no such check.
\item \textit{\textcolor{dimGround}{Grounding}} asks what the reasoning is anchored in. A long task changes the scene, so the plan must follow it. A behaviour tree acts only on conditions written in advance~\cite{iovino2022survey}. We call grounding spatial when the reasoning uses a structured representation such as a scene graph, perceptual when it works on images, and language-only when it uses text alone.
\item \textit{\textcolor{dimMem}{Memory persistence}} asks what information the framework keeps. A long task needs facts from earlier steps, such as where an object was last seen, which a reactive policy does not keep. Memory that carries over to later tasks is persistent. Memory that is cleared after each session is session-only. This is distinct from context-window size~\cite{chen2026horizongap}.
\item \textit{\textcolor{dimAgent}{Agent topology}} asks how many models reason. Separate roles let one model plan while another checks, unlike a single end-to-end network. A framework is multi-agent if two or more foundation models reason with distinct roles. A policy that only executes is not an agent.
\end{itemize}

Table~\ref{tab:taxonomy} applies the five dimensions to every framework, grouped by planning structure and feedback loop and sorted by year.

\begin{table}[!h]
\centering
\caption{The twenty-one frameworks on the five design dimensions of Fig.~\ref{fig:loop}.}
\label{tab:taxonomy}
\vspace{-2mm}

\scriptsize
\setlength{\tabcolsep}{2pt}
\begin{tabular*}{\linewidth}{@{\extracolsep{\fill}}lllllllll@{}}
\toprule
Framework & Year & \textcolor{dimPlan}{\textbf{Plan}} & \textcolor{dimLoop}{\textbf{Loop}} & \textcolor{dimGround}{\textbf{Ground.}} & \textcolor{dimMem}{\textbf{Memory}} & \textcolor{dimAgent}{\textbf{Agents}} & HW & Benchm. \\
\midrule
\multicolumn{9}{@{}l}{\textit{Hierarchical, closed loop}} \\
STEP Planner~\cite{zhou2025stepplanner} & 2025 & hier. & model check & lang. & session & multi & real & WAH-NL \\
COHERENT~\cite{liu2025coherent} & 2025 & hier. & model check & spatial & session & multi & demo & BEHAVIOR-1K \\
RoboMemory$^\dagger$~\cite{lei2025robomemory} & 2025 & hier. & model check & spatial & persist. & multi & real & EmbodiedBench \\
ALRM$^\dagger$~\cite{santos2026alrm} & 2026 & hier. & env.\ check & lang. & session & multi & sim & own \\
Goal2Skill$^\dagger$~\cite{liu2026goal2skill} & 2026 & hier. & model check & percept. & session & single & sim & RMBench \\
BATON$^\dagger$~\cite{xu2026baton} & 2026 & hier. & model check & percept. & persist. & single & real & RoboMemArena \\
RoboClaw~\cite{li2026roboclaw} & 2026 & hier. & model check & percept. & persist. & single & real & own \\
CL-MAF~\cite{he2026closedloop} & 2026 & hier. & model check$^{a}$ & percept. & persist. & multi & real & own \\
VoLo$^\dagger$~\cite{chen2026volo} & 2026 & hier. & model check & percept. & session & single & real & own \\
REMAC~\cite{yuan2025remac} & 2026 & hier. & model check & percept. & persist. & multi & real & RoboCasa \\
\midrule
\multicolumn{9}{@{}l}{\textit{Hierarchical, open loop}} \\
MLDT~\cite{wu2024mldt} & 2024 & hier. & open & lang. & session & single & demo & LongTasks \\
Hi Robot~\cite{shi2025hirobot} & 2025 & hier. & open & percept. & session & single & real & own \\
HiTOC~\cite{huang2026toward} & 2026 & hier. & open & percept. & session & multi & sim & MAP-THOR \\
2AM$^\dagger$~\cite{hu20262am} & 2026 & hier. & open & percept. & session & single & sim & LIBERO-Mem \\
\midrule
\multicolumn{9}{@{}l}{\textit{Flat, closed loop}} \\
MoMa-LLM~\cite{honerkamp2024momallm} & 2024 & flat & env.\ check & spatial & session & single & real & iGibson \\
FCRF~\cite{song2025fcrf} & 2025 & flat & env.\ check & lang. & persist. & multi & demo & ALFWorld \\
COME-robot~\cite{zhi2025comerobot} & 2025 & flat & model check & spatial & session & single & real & own \\
BUMBLE~\cite{shah2024bumble} & 2025 & flat & env.\ check & percept. & persist. & single & real & own \\
CaP-X~\cite{fu2026capx} & 2026 & flat & model check & percept. & persist. & multi & real & CaP-Bench \\
\midrule
\multicolumn{9}{@{}l}{\textit{Flat, open loop}} \\
RAI~\cite{rachwal2025rai} & 2025 & flat & open & percept. & session & multi & demo & none \\
ROSA~\cite{royce2024rosa} & 2025 & flat & open & lang. & session & single & demo & none \\
\bottomrule
\end{tabular*}

\smallskip
\begin{minipage}{\linewidth}\scriptsize
Loop: who checks a step, a model or the environment.
$^{a}$\,Check accuracy reported.
HW: real-robot results with numbers (real), real-robot demos without numbers (demo) or simulation only (sim).
$^\dagger$\,Preprint at the time of writing.
\end{minipage}
\vspace{-3mm}

\end{table}

\section{Comparison Along the Five Dimensions}
\label{sec:strategies}

\textbf{\textcolor{dimPlan}{Planning structure.}} Fourteen frameworks are hierarchical and seven are flat. MLDT~\cite{wu2024mldt} uses three levels so that open models under 15B parameters can plan everyday tasks. The same decomposition does not help GPT-4: run few-shot on LongTasks, it scores 3\% against 81\% for ReAct~\cite{yao2023react}. STEP Planner~\cite{zhou2025stepplanner} builds a subgoal tree and backtracks when a separate model judges a subgoal inconsistent. On WAH-NL~\cite{choi2024lotabench} it reaches 40\% task success against 6\% for the strongest baseline. Hi Robot~\cite{shi2025hirobot} delegates one command at a time to a VLA policy and reports over 40\% higher instruction accuracy than GPT-4o as its high level, on three real-robot tasks.

\textbf{\textcolor{dimLoop}{Feedback loop.}} Fifteen frameworks are closed-loop: FCRF~\cite{song2025fcrf}, ALRM~\cite{santos2026alrm}, BUMBLE~\cite{shah2024bumble} and MoMa-LLM~\cite{honerkamp2024momallm} take the failure signal from the environment, the tools or the system, and the other eleven use a model (Sect.~\ref{sec:discussion}). Closing the loop pays off where it is measured. Removing Goal2Skill's~\cite{liu2026goal2skill} reflection step lowers success from 28.0\% to 17.5\% on two RMBench tasks. CL-MAF~\cite{he2026closedloop} reaches 63\% success under disturbances against 7--20\% for baselines, on real hardware. COME-robot~\cite{zhi2025comerobot} has GPT-4V check each step from wrist-camera images and reaches 65\% success against 30\% for an augmented Code as Policies~\cite{liang2022codeaspolicies} baseline in 20 real mobile-manipulation trials. RoboClaw~\cite{li2026roboclaw} pairs each skill with a reset policy and reports a success rate 25 percentage points higher on a long-horizon task on a real robot. Closing the loop also has a cost: ALRM takes 11 to 392\,s per task in tool mode, depending on the model. In open-loop designs such as MLDT~\cite{wu2024mldt} and HiTOC~\cite{huang2026toward}, a wrong decomposition propagates through every lower level.

\textbf{\textcolor{dimGround}{Grounding.}} Twelve frameworks reason over images, five over language alone and four over a structured spatial representation. RoboMemory~\cite{lei2025robomemory} keeps a spatial knowledge graph of object relations. In its ablation, removing it lowers success on EB-ALFRED from 67\% to 47\%, the largest drop of any component.

\textbf{\textcolor{dimMem}{Memory persistence.}} Eight frameworks keep memory across tasks. BATON~\cite{xu2026baton} explores each subtask separately and stores the solution for later reuse. On Robo\-Mem\-Arena it reaches 63.5\% task success against 46.1\% for the strongest prior method, and it reports results on a real arm. Among session-only designs, 2AM~\cite{hu20262am} gives all task memory to an agent and keeps the action model stateless. Against its own aligned baseline, strict success is slightly lower (11.8\% vs.\ 12.3\%), as its authors state. Hi Robot keeps no memory between calls, which its authors list as a failure mode. In Goal2Skill, working memory adds little (27.7\% to 28.0\%), whereas its error register raises success to 35.3\%.

\textbf{\textcolor{dimAgent}{Agent topology.}} Ten frameworks use two or more reasoning models, and three of them coordinate several robots: REMAC~\cite{yuan2025remac}, CL-MAF and COHERENT~\cite{liu2025coherent}. COHERENT pairs a task-assigner LLM with one executor LLM per robot and reaches 97.5\% success against 62.5\% for a single central LLM on 40 simulated tasks. REMAC's rate of turning a weak plan into the optimal one ranges from 12.5\% to 82.5\% across six reasoning models, so its gains depend on the backbone. Without its perception tool, CL-MAF's success drops to near zero on all six tasks.

\section{Discussion}
\label{sec:discussion}

\textbf{Agentic frameworks help where they are tested against end-to-end policies.} Eight of the twenty-one papers compare against a VLA on the same tasks, five of them on a real robot. On a real arm, VoLo reaches 42.9\% success against 14.3\% for $\pi_{0.5}$~\cite{black2025pi05} on 14 tasks. BATON reaches 47.5\% task success against 7.5\% for $\pi_{0.5}$ alone. RoboClaw reports about 30\% against 5\% for $\pi_{0.5}$ alone on a long-horizon task, read from a plot. CL-MAF succeeds in 39 of 60 real trials against 26 for a fine-tuned $\pi_0$~\cite{black2025pi0}, and Hi Robot outperforms a flat $\pi_0$ on all three of its real-robot tasks, again shown only in a plot. In simulation, Goal2Skill reaches 32.4\% on RMBench against 8.8\% for $\pi_{0.5}$, and CaP-X beats $\pi_{0.5}$ under instruction perturbations but trails it under position perturbations in two of three suites. 2AM raises relaxed success over an aligned $\pi_0$ baseline from 37.4\% to 63.0\%, but not strict success. Strict success counts a task as failed when the robot repeats a step beyond the requested count, whereas relaxed success accepts it once the full ordered goal is reached.

\textbf{Self-assessment is rarely measured.} In eleven frameworks a foundation model judges whether a step worked. The papers themselves show that this judgement can fail. STEP Planner's authors trace errors in 27\% of all tasks to it. RAI's~\cite{rachwal2025rai} agents are told to verify success from camera images but often misjudge it in simulation, with no step that corrects course. Only CL-MAF reports how often its checker detects a failure: 90--100\% on failures injected during tests. COME-robot reports how often detected failures are recovered, not how often they are detected. No framework reports how often a checker wrongly reports success. Such errors are folded into the end-task success rate.

\textbf{Results cannot be compared across frameworks.} No two frameworks report results on the same benchmark, although some benchmarks share an environment: WAH-NL builds on VirtualHome, and EB-ALFRED and ALFWorld build on ALFRED. Task length ranges from 77 steps on average in MLDT's LongTasks to over 1,000 in BATON. Metrics also differ. 2AM reports 76.3\% completion but 11.8\% strict success on the same runs. Twelve frameworks report real-robot numbers, five show the real robot only in qualitative demos, and four are evaluated in simulation only. Runtime and compute cost are rarely reported.

\section{Open Research Questions}
\label{sec:open}

\textbf{How should agentic robot systems be compared?} Existing benchmarks answer different questions: EmbodiedBench~\cite{yang2025embodiedbench} evaluates multimodal models as embodied agents, and RoboArena~\cite{atreya2025roboarena} ranks generalist policies on real robots. None of them compares agent architectures while the executor and the foundation model stay fixed, which is what a choice between designs requires. We therefore suggest that comparisons share the executor, the skill library and the foundation model, match the budget of model calls, report the executor alone as a baseline and vary one design dimension at a time.

\textbf{How accurate is self-assessment?} In a long task, the success check decides whether an error is caught or carried into every later step, so it should be evaluated like any other classifier. Papers should report how often it accepts a failed step and rejects a successful one on naturally occurring failures, and how often detected failures are recovered.

\textbf{When do agentic frameworks pay off?} The benefit depends on the planner and the executor: the decomposition of MLDT helps small open models but not GPT-4, and VoLo succeeds as often without its VLA tool as with it on a real robot (45.2\% against 42.9\%), although in simulation removing the VLA lowers success from 41.8\% to 17.8\%. As VLAs improve, it remains open whether the gap to end-to-end policies holds and at what cost in model calls and latency the layer is worth keeping.

\section{Conclusion}
\label{sec:conclusion}

We have compared twenty-one agentic frameworks for long-horizon robotic tasks along five design dimensions, based on the evidence each paper reports. Where an agentic framework is tested against a VLA on the same tasks, it raises success in most of the eight papers, often by a wide margin. Beyond this, the evidence does not show which design choices matter, and we see this as the main conclusion of our comparison: agentic robot systems lack a common evaluation protocol. As a first step toward it, our ongoing work compares a single LLM with tools, a multi-agent design and a skill-based design on long-horizon pick-and-place tasks with a mobile manipulator, in simulation and on the real robot. All three share the executor, the skill library and the foundation model and are compared in pairs that differ in one design dimension, and we score every success check against ground truth to measure how often it accepts failed steps and rejects successful ones.

\begin{credits}
\subsubsection{\discintname}
The authors have no competing interests to declare that are relevant to the content of this article.

\subsubsection{Declaration on Generative AI.}
Claude Opus 5.5 (Anthropic, October 2026) was used to improve the language and grammar of the text. 
\end{credits}

\bibliographystyle{spmpsci}
\bibliography{refs}

\begin{thebibliography}{10}
\providecommand{\url}[1]{{#1}}
\providecommand{\urlprefix}{URL }
\expandafter\ifx\csname urlstyle\endcsname\relax
  \providecommand{\doi}[1]{DOI~\discretionary{}{}{}#1}\else
  \providecommand{\doi}{DOI~\discretionary{}{}{}\begingroup \urlstyle{rm}\Url}\fi

\bibitem{atreya2025roboarena}
Atreya, P., Pertsch, K., Lee, T., et~al.: {RoboArena}: Distributed real-world evaluation of generalist robot policies.
\newblock In: Proc.\ CoRL (2025)

\bibitem{bandi2025rise}
Bandi, A., Kongari, B., Naguru, R., et~al.: The rise of agentic {AI}: A review of definitions, frameworks, architectures, applications, evaluation metrics, and challenges.
\newblock Future Internet \textbf{17}(9), 404 (2025)

\bibitem{black2025pi05}
Black, K., Brown, N., Darpinian, J., et~al.: $\pi_{0.5}$: A vision-language-action model with open-world generalization.
\newblock In: Proc.\ CoRL (2025)

\bibitem{black2025pi0}
Black, K., Brown, N., Driess, D., et~al.: $\pi_0$: A vision-language-action flow model for general robot control.
\newblock In: Proc.\ RSS (2025)

\bibitem{chen2026horizongap}
Chen, M., Wang, L., Qu, B.: The horizon gap: Planning, memory, execution, training, and evaluation for long-horizon {LLM} agents.
\newblock arXiv:2608.06663 (2026)

\bibitem{chen2026volo}
Chen, S., Hadfield, H., Zook, A., et~al.: {VoLo}: A physical orchestrator for open-vocabulary long-horizon manipulation.
\newblock arXiv:2606.07723 (2026)

\bibitem{choi2024lotabench}
Choi, J.W., Yoon, Y., Ong, H., et~al.: {LoTa-Bench}: Benchmarking language-oriented task planners for embodied agents.
\newblock In: Proc.\ ICLR (2024)

\bibitem{dao2026agentic}
Dao, M.D., Le, Q.M., Lam, H.T., et~al.: Agentic design patterns: A system-theoretic framework.
\newblock arXiv:2601.19752 (2026)

\bibitem{fu2026capx}
Fu, L., Yu, J., El-Refai, K., et~al.: {CaP-X}: A framework for benchmarking and improving coding agents for robot manipulation.
\newblock In: Proc.\ ICML (2026)

\bibitem{garrett2021integrated}
Garrett, C.R., Chitnis, R., Holladay, R., et~al.: Integrated task and motion planning.
\newblock Annu. Rev. Control Robot. Auton. Syst. \textbf{4}, 265--293 (2021)

\bibitem{he2026closedloop}
He, Y.X., Wei, L., Cen, H., et~al.: A closed-loop multi-agent framework for robust multi-robot manipulation.
\newblock In: Proc.\ RSS (2026)

\bibitem{honerkamp2024momallm}
Honerkamp, D., B{\"u}chner, M., Despinoy, F., et~al.: Language-grounded dynamic scene graphs for interactive object search with mobile manipulation.
\newblock IEEE Robot. Autom. Lett. \textbf{9}(10), 8298--8305 (2024)

\bibitem{hu20262am}
Hu, Y., Chen, F., Cao, X., et~al.: {2AM}: Grounding agent-side memory as guidance for steerable action models in long-horizon manipulation.
\newblock arXiv:2609.11308 (2026)

\bibitem{huang2026toward}
Huang, S.Y., Wang, L., Wong, V.W.S.: Toward agentic {AI}: Task-oriented communication for hierarchical planning of long-horizon tasks.
\newblock In: Proc.\ IEEE ICC (2026)

\bibitem{huang2024rekep}
Huang, W., Wang, C., Li, Y., et~al.: {ReKep}: Spatio-temporal reasoning of relational keypoint constraints for robotic manipulation.
\newblock In: Proc.\ CoRL (2024)

\bibitem{iovino2022survey}
Iovino, M., Scukins, E., Styrud, J., et~al.: A survey of behavior trees in robotics and {AI}.
\newblock Robot. Auton. Syst. \textbf{154}, 104096 (2022)

\bibitem{lei2025robomemory}
Lei, M., Cai, H., Yang, Y., et~al.: {RoboMemory}: A brain-inspired multi-memory agentic framework for interactive environmental learning in physical embodied systems.
\newblock arXiv:2508.01415 (2025)

\bibitem{li2026roboclaw}
Li, R., Zhou, Y., Zhu, Y., et~al.: {RoboClaw}: An agentic framework for scalable long-horizon robotic tasks.
\newblock In: Proc.\ ECCV (2026)

\bibitem{li2026grhp}
Li, X., Tian, G., Cui, Y., et~al.: {GRHP}: Graph-fused hierarchical planning for embodied long-horizon robotic task.
\newblock Eng. Appl. Artif. Intell. \textbf{165}, 113413 (2026)

\bibitem{liang2022codeaspolicies}
Liang, J., Huang, W., Xia, F., et~al.: Code as policies: Language model programs for embodied control.
\newblock In: Proc.\ IEEE ICRA (2023)

\bibitem{liu2025coherent}
Liu, K., Tang, Z., Wang, D., et~al.: {COHERENT}: Collaboration of heterogeneous multi-robot system with large language models.
\newblock In: Proc.\ IEEE ICRA (2025)

\bibitem{liu2026goal2skill}
Liu, Z., Hu, Z., Ning, X., et~al.: {Goal2Skill}: Long-horizon manipulation with adaptive planning and progress verification.
\newblock arXiv:2604.13942 (2026)

\bibitem{rachwal2025rai}
Rachwa{\l}, K., Majek, M., Boczek, B., et~al.: {RAI}: Flexible agent framework for embodied {AI}.
\newblock In: Proc.\ PAAMS Workshops (2025)

\bibitem{royce2024rosa}
Royce, R., Kaufmann, M., Becktor, J., et~al.: Enabling novel mission operations and interactions with {ROSA}: The robot operating system agent.
\newblock In: Proc.\ IEEE Aerospace Conf. (2025)

\bibitem{salimpour2025towards}
Salimpour, S., Fu, L., Rachwa{\l}, K., et~al.: Towards embodied agentic {AI}: Review and classification of {LLM}- and {VLM}-driven robot autonomy and interaction.
\newblock arXiv:2508.05294 (2025)

\bibitem{santos2026alrm}
dos Santos, V.G., Khadraoui, I., Farhat, I., et~al.: {ALRM}: Agentic {LLM} for robotic manipulation.
\newblock arXiv:2601.19510 (2026)

\bibitem{shah2024bumble}
Shah, R., Yu, A., Zhu, Y., et~al.: {BUMBLE}: Unifying reasoning and acting with vision-language models for building-wide mobile manipulation.
\newblock In: Proc.\ IEEE ICRA (2025)

\bibitem{shi2025hirobot}
Shi, L.X., Ichter, B., Equi, M., et~al.: {Hi Robot}: Open-ended instruction following with hierarchical vision-language-action models.
\newblock In: Proc.\ ICML (2025)

\bibitem{song2025fcrf}
Song, Y., Zhang, J., Gu, Z., et~al.: {FCRF}: Flexible constructivism reflection for long-horizon robotic task planning with large language models.
\newblock In: Proc.\ IEEE/RSJ IROS (2025)

\bibitem{wu2024mldt}
Wu, Y., Zhang, J., Hu, N., et~al.: {MLDT}: Multi-level decomposition for complex long-horizon robotic task planning with open-source large language model.
\newblock In: Proc.\ DASFAA (2024)

\bibitem{xu2026baton}
Xu, B., Shang, Y., Ferrara, E.: Don't drop the {BATON}: Long-horizon robot manipulation via agentic subtask exploration and transition-aware memory.
\newblock arXiv:2608.16889 (2026)

\bibitem{yang2025embodiedbench}
Yang, R., Chen, H., Zhang, J., et~al.: {EmbodiedBench}: Comprehensive benchmarking multi-modal large language models for vision-driven embodied agents.
\newblock In: Proc.\ ICML (2025)

\bibitem{yao2023react}
Yao, S., Zhao, J., Yu, D., et~al.: {ReAct}: Synergizing reasoning and acting in language models.
\newblock In: Proc.\ ICLR (2023)

\bibitem{yuan2025remac}
Yuan, P., Ma, A., Yao, Y., et~al.: {REMAC}: Self-reflective and self-evolving multi-agent collaboration for long-horizon robot manipulation.
\newblock Pattern Recognit. \textbf{182}, 114831 (2026)

\bibitem{zhi2025comerobot}
Zhi, P., Zhang, Z., Zhao, Y., et~al.: Closed-loop open-vocabulary mobile manipulation with {GPT-4V}.
\newblock In: Proc.\ IEEE ICRA (2025)

\bibitem{zhou2025stepplanner}
Zhou, T., Wang, Z., Ao, H., et~al.: {STEP Planner}: Constructing cross-hierarchical subgoal tree as an embodied long-horizon task planner.
\newblock In: Proc.\ IEEE/RSJ IROS (2025)

\end{thebibliography}

\end{document}